\documentclass[letterpaper, 10pt, conference]{ieeeconf}
\usepackage{amsmath,amssymb,booktabs,graphicx,array,cite}
\usepackage[hidelinks,pdfusetitle]{hyperref}
\graphicspath{{figures/}}

\begin{document}
\title{HumarGen: Human-Like Arm Posture Generation for Long-Horizon Wrist Tracking in Humanoids}
\author{Lequn Fu$^{1}$, Xiao Li$^{1}$, Jie Zhang$^{1}$, Yuhan Dou$^{1}$, Wei Yu$^{1}$, Shiqi Li$^{1,\dagger}$}

\maketitle

\footnotetext[1]{The authors are with The Huazhong University of Science and Technology, Wuhan 430074, China. {$^{\dagger}$Corresponding author.} {\tt\small  e-mail: fulq@hust.edu.cn; li\_xiao@hust.edu.cn; d202480318@hust.edu.cn; yuwei242817@gmail.com; 244033717@qq.com; sqli@hust.edu.cn}}

\begin{abstract}
A humanoid arm can reach the same wrist pose with different elbow postures. Over an uninterrupted stream of wrist commands, each posture determines which configurations the arm can reach on the next step. HumarGen proposes a seven-joint posture from the past second of joint and wrist motion, corrects its wrist error, and compares it with a second solution computed from the previous command. During training, the complete tracker supplies the histories the predictor will encounter at deployment. Wrist-compatible demonstrations provide posture labels for these histories. Across 77 unseen LaFAN1 recordings, both wrists meet the 1\,mm and $0.2^\circ$ tolerances on 93.14\% of 827,637 commands, compared with 79.70\% for the strongest numerical baseline, a midpoint DLS pair that adds a joint-midpoint candidate to damped least squares (DLS) under the same selection rule. Across three training seeds, training on tracker rollouts reduces the mean distance to the demonstrated elbow from 50.23 to 33.08\,mm relative to offline training with the same number of updates. In three paired trials on Tiangong, HumarGen averaged 28.40\,mm from the demonstrated elbows on commands tracked by both solvers, compared with 67.21\,mm for warm-start DLS. Project page: \url{https://lequn-f.github.io/HumarGen/}.
\end{abstract}
\section{Introduction}
Humanoid teleoperation and demonstration collection often specify only the two wrist poses \cite{anyteleop2023,openvision2024,h2o2024}. For a seven-joint arm, each wrist pose leaves a one-dimensional family of elbow placements, and the solver must choose one at every command. The choice matters beyond the current step. It fixes the joint travel available for the next target, and it determines whether the arm moves like the person whose wrists are being followed. We call a posture human-like when it agrees with retargeted human demonstrations at the same wrist pose.

Warm-start inverse kinematics (IK) carries the previous solution forward, so its redundancy resolution depends on the path \cite{luo1992drift,dampclassic,chiaverini1997}. On 77 uninterrupted LaFAN1 recordings retargeted to Tiangong, damped least squares (DLS) tracks both wrists on 85.15\% of commands in the first five seconds but on 59.50\% at 55--60\,s (Fig.~\ref{fig:time}). Among its missed single-arm targets, 93.88\% have a joint within $1^\circ$ of a limit, compared with 5.61\% among tracked targets. In a separate replay, resetting DLS to the demonstrated joints every 125 commands restores tracking to 94.51\%, but an operator who sends only wrist commands cannot supply such resets. Additional numerical starts help only partly. At a single-core runtime similar to ours, eight-start DLS tracks 76.59\% of commands.

Learned solvers can supply posture preferences, but they are trained on demonstrated inputs. Elbow-target IK predicts an elbow position and recovers the joints numerically \cite{chen2025hlik,shi2026sew}. Generative IK samples configurations for an individual target \cite{ames2022ikflow,ikdiffuser2025}. A sequential solver, however, conditions on the configurations it has itself reached. Once these leave the demonstrated distribution, the synchronized demonstration may no longer describe a sensible next posture.

\begin{figure*}[!t]
  \centering\includegraphics[width=.95\textwidth]{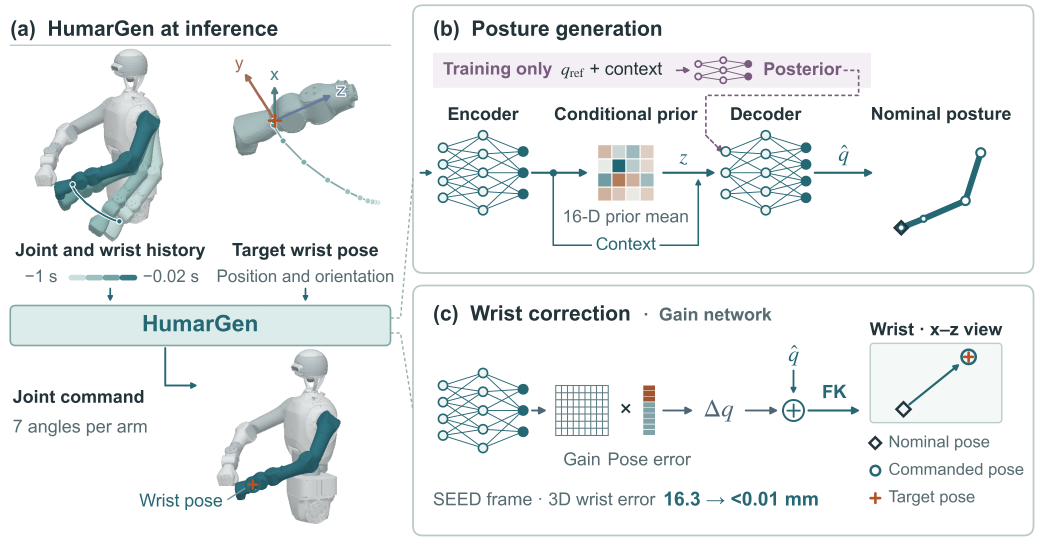}
  \caption{History branch of the deployed HumarGen tracker. (a) Past joint and wrist states and the current wrist target specify the next command. Four past postures illustrate the one-second history. (b) The encoder and conditional prior predict a posture using the prior mean. The posterior sees the reference angles during training. (c) The gain maps wrist pose error to a joint correction. The inset projects one BONES-SEED example onto the $x$--$z$ plane and reports its three-dimensional position error. The previous-command candidate and the per-arm selection rule are described in Sec.~\ref{sec:tracker}.}
  \label{fig:overview}
\end{figure*}

HumarGen predicts the whole-arm posture from recent wrist motion and its own joint history (Fig.~\ref{fig:overview}). At each command it corrects this proposal toward the wrist target, computes a second candidate from the previous command, and selects one for each arm. Our key idea is to train the predictor on the states reached by this complete tracker and to let the wrist target, rather than the time index, define which demonstrations are valid labels. If a rollout reaches the target with the elbow lower than in the synchronized demonstration, another demonstration with a similar wrist pose and a lower elbow can supply the label. Deployment requires only the current wrist targets, past solver states and robot kinematics.

On LaFAN1, HumarGen tracks both wrists on 93.14\% of commands and roughly halves the mean elbow distance of the strongest numerical baseline. On the physical Tiangong, three paired trials reproduce the elbow difference under identical wrist commands. We make three contributions.
\begin{itemize}
\item We train a posture predictor on rollouts of the complete tracker, with wrist-compatible demonstrations as labels. At equal update budgets, this training reduces the mean distance to the synchronized elbow by 34\% across three seeds.
\item We combine the history-conditioned proposal with a previous-command candidate, tracking 93.14\% of uninterrupted LaFAN1 commands versus 79.70\% for the best numerical baseline.
\item We quantify how missed wrist targets coincide with joint-limit proximity during continuous replay. To compare elbows at matched wrist accuracy, we score them against postures from other held-out recordings and report the coverage of this reference.
\end{itemize}
\section{Related Work}
\subsection{Selecting a configuration for a wrist target}
Damped least squares (DLS) reduces sensitivity to ill-conditioned task Jacobians \cite{dampclassic}. For cyclic end-effector paths, pseudoinverse control can produce joint drift even when the wrist returns to its starting pose \cite{luo1992drift}. Task-priority methods can use the remaining degrees of freedom to track a secondary posture objective \cite{chiaverini1997}. Shoulder--elbow--wrist (SEW) coordinates make the remaining swivel freedom explicit \cite{elias2024}. Analytical solvers exploit joint-axis geometry \cite{ikgeo2025}, while graph formulations, convex relaxations, and trajectory optimization can incorporate constraints across joints or time \cite{graphik2022,ikspark2024,wolinski2025predictive,curobo2023}. Each formulation still needs a criterion for choosing among feasible postures. Learned elbow and SEW targets supply such preferences from demonstrations \cite{chen2025hlik,shi2026sew}. Our Tiangong experiments include both elbow-target IK and SEW-guided differential IK.

\subsection{Learning an inverse map from demonstrations}
CycleIK uses FK during training to supervise Cartesian accuracy \cite{cycleik2023}. IKFlow, generative graphical IK, IKDiffuser, and conditional flows model several configurations for a target \cite{ames2022ikflow,ggik2025,ikdiffuser2025,conditional2026}. MorphIK also conditions prediction on the robot morphology \cite{morphik2026}. For a sequence of targets, CppFlow searches among sampled configurations for a consistent path \cite{cppflow2024}. HumarGen addresses the causal setting in which the next target arrives without the rest of the path. Its conditional variational model \cite{sohn2015cvae} uses the prior mean so a new latent sample cannot introduce a jump between commands.

Three methods are particularly relevant to our comparison. HL-IK predicts an elbow target and uses numerical IK to recover joint angles \cite{chen2025hlik}. Pose Distance Fields guide a numerical solve toward demonstrated configurations \cite{gu2026pdf}. MimicIK couples a generative joint predictor with FK consistency and task refinement \cite{yang2026mimicik}. HumarGen also separates posture prediction from Cartesian correction. We examine what the predictor learns when its inputs include the configurations reached during rollout and when several wrist-compatible demonstrations can supply the next label.

DAgger collects supervision at states visited by the learner \cite{ross2011dagger}. Scheduled sampling exposes sequence models to their own predictions during training \cite{bengio2015scheduled}. Here the full wrist tracker determines the next state, including Cartesian correction, rate limits and candidate selection. Selecting a compatible demonstration also resembles the minimum-loss assignment in multiple-choice learning \cite{lee2016mcl}. Our predictor selects among observed labels for a wrist target and outputs one arm posture at deployment. Multiple-choice ensembles assign a training example to one of several predicted outputs.

\subsection{Human motion as supervision}
Teleoperation interfaces map human motion to robot commands \cite{anyteleop2023,openvision2024,h2o2024}, and full-body trackers learn humanoid movement from retargeted trajectories \cite{phc2023,omni2024,humanplus2024,exbody2024,exbody22026,gmr2026}. Adversarial and diffusion-based motion priors learn movement style from examples \cite{amp2021,ase2022,asmanipulate,beyond2025}. These methods track whole-body references. In our setting the operator specifies only the wrists, and retargeted motion serves as posture supervision and as the reference for evaluation.
\section{Method}
\subsection{Task and reference motion}
Every 20\,ms the solver takes a tool center point (TCP) target $T_t^*=(p_t^*,R_t^*)$ for each wrist in the robot frame and returns seven angles per arm. Its previous outputs and their FK poses form the next history.

\begin{figure}[!t]
  \centering\includegraphics[width=\columnwidth]{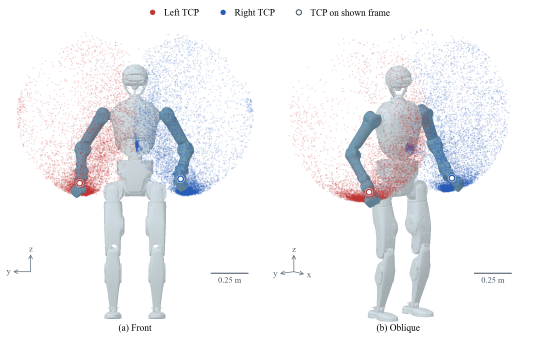}
  \caption{Reference wrist positions in the pelvis frame. The plot shows 10,000 paired FK samples drawn from 71,132 non-mirrored clips. Red and blue denote the two arms. The rings locate the wrists of the displayed configuration.}
  \label{fig:workspace}
\end{figure}

We train on BONES-SEED motion \cite{bonesseed2026} retargeted with NVIDIA's SOMA Retargeter \cite{somaretgt}. We map the arm channels of the G1-format trajectories to Tiangong's joint order and compute the wrist poses with Tiangong FK. The reference therefore describes retargeted robot motion, and differences in joint axes and link lengths can change its relation to the original human posture. The archive has 142,220 clips, including 71,088 mirrors. Keeping each source with its mirror, we split it into 134,759 training and 7,461 held-out clips, giving 125.1 million training frames at 50\,Hz. Figure~\ref{fig:workspace} shows where the wrists occur in the source motions. For LaFAN1 we use the Tiangong retargets in the GMR archive and recompute the wrist targets by Tiangong FK.

\subsection{Predicting a whole-arm posture from recent motion}
For one arm let $q\in\mathbb R^7$, and let $p(q)$ and $R(q)$ be its wrist position and rotation. We encode each rotation by its first two columns \cite{rotation2019} and write $u(T)=[3p,\,r_6(R)]$. The history contains 11 past samples at lags $50,45,40,35,30,25,20,15,10,5,1$ ticks. The final sample is the previous command, so the network sees both the motion over the last second and the most recent configuration. On startup the initial configuration fills the buffer, and no future targets are needed.

For each past sample $i$, the encoder receives $q_i$ and $u(T_i)-u(T_t^*)$. It also receives $u(T_t^*)$ and an arm-side indicator. The two arms share weights. The encoder's 128-dimensional context supplies a conditional Gaussian prior over a 16-dimensional latent, and the decoder maps context and latent to seven angles. During training a posterior also observes the reference angles. The deployed conditional variational autoencoder (CVAE) decodes the prior mean at inference.

We draw four windows per training clip, giving 539,036 windows. Over five passes, the loss fits the reference joints with a smooth $L_1$ loss and the FK pose features with weight 0.35. For the variational model we average the losses on the prior-mean prediction and a posterior sample and add the mean posterior-to-prior KL divergence with weight 0.002.

These histories come from recorded motion. To expose the predictor to the histories it will produce itself, we run one further pass of 16-step closed-loop windows with up to 4,096 parallel rollouts. We perturb starting configurations and include stationary targets. At every tick, the frozen tracker executes the proposal, and the resulting joints and FK wrist poses enter the next history. For supervision we always retain the synchronized demonstration and also admit training-bank configurations whose wrists lie within 20\,mm and $8^\circ$ of the commanded wrist. Among eligible labels we select the configuration nearest the rollout output under the larger of two deviations, elbow distance scaled by 35\,mm and joint MAE scaled by 0.23\,rad. The joint loss uses that label and the FK loss continues to use the commanded wrist. Both label selection and access to demonstrated configurations end with training.

\begin{figure*}[!t]
\centering\includegraphics[width=\textwidth]{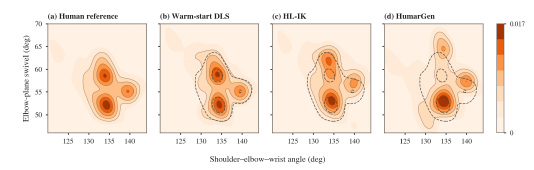}
\caption{Elbow flexion and swivel in the most populated BONES-SEED wrist neighborhood tracked by all three methods, containing 1,152 right-arm samples from 20 motion groups. All panels share the density scale and bandwidth. Dashed contours mark two reference density levels. Flexion is the included shoulder--elbow--wrist angle. Swivel is measured around the shoulder--wrist axis.}
\label{fig:angle}\end{figure*}

\subsection{Correcting the wrist while retaining the posture}
\label{sec:tracker}
For Cartesian correction we use $f(q)=[4p(q),r_6(R(q))]$. A shared network $G_\theta$ maps the seven angles, scaled wrist position, rotation columns and arm side to a $7\times9$ gain. Its target is the damped inverse differential of $f$, computed offline on perturbed training configurations,
\begin{equation}
 G^*=(J^\top J+\lambda^2 I_7)^{-1}J^\top,\quad J=\partial f/\partial q,\quad \lambda=0.035.
 \label{eq:teacher}
\end{equation}
The position factors in $u$ and $f$ balance metres against rotation-matrix entries. At runtime the network proposes $d=G_\theta(q,p,R,s)\,[f^*-f(q)]$, where $s$ denotes the arm side. We bound $\|d\|_\infty$, clip the candidate to the permitted joint interval, and keep the update only when FK reduces
\begin{equation}
 E(q)=\|p_t^*-p(q)\|_2^2+0.035\|R_t^*-R(q)\|_F^2.
\end{equation}
Every gain update in both branches passes this check. Below, the values in parentheses bound $\|d\|_\infty$ in radians. The history candidate receives two updates (0.15, 0.10), is clipped to the per-tick joint interval, and receives two more (0.075, 0.035). Table~\ref{tab:networks} lists the learned modules.

\begin{table}[!t]\centering\footnotesize
\caption{Learned modules of the deployed tracker, shared by both arms. Hidden layers use SiLU. History widths are encoder / decoder.}\label{tab:networks}
\setlength{\tabcolsep}{3pt}\begin{tabular*}{\columnwidth}{@{\extracolsep{\fill}}llrl@{}}\toprule
Module & Hidden widths & Params & Training data\\\midrule
History predictor & 256, 128 / 192 & 115k & 539,036 windows\\
Learned gain $G_\theta$ & 256, 256, 256 & 152k & perturbed configurations\\
Local update & 4 heads, 256 & 380k & 67,400 clips\\
Long-reach update & 256, 256, 128 & 114k & 67,400 clips\\
Posture recovery & 192, 192, 192 & 79k & 539,036 frames\\
Posture adjustment & 192, 192 & 44k & rollout states\\\midrule
Total & & 0.88M & \\\bottomrule
\end{tabular*}
\end{table}

\paragraph{Previous-command candidate}
This candidate is computed by separately trained, frozen networks from the last joint command and the new wrist target. A local update network handles small wrist changes, and a long-reach network takes over when the wrist must move more than 60\,mm or $\|R-R_t^*\|_F>0.35$. Both are trained on a bank of 67,400 BONES-SEED training clips, using demonstrated and perturbed configurations with losses on FK wrist pose and reference joints. After two gain updates (0.075, 0.035), a recovery network estimates the displacement that would return the arm toward a demonstrated posture. It is trained on training frames perturbed along directions that approximately preserve the wrist pose, mixed with clean frames, using a smooth $L_1$ loss ($\beta=0.09$) for 3,200 updates. The recovery step activates only when this estimate exceeds the 96th percentile of its magnitude on unperturbed training clips (0.2882\,rad) and moves each joint by at most 0.016\,rad. An arm already within tolerance accepts the result only if it remains within tolerance after one further wrist correction (0.035).

\paragraph{Selection and final adjustment}
For each arm, the tracker keeps the history candidate if it meets both wrist tolerances or has the smaller maximum normalized squared wrist error, and otherwise uses the previous-command candidate. A posture-adjustment network, trained on rollout states to predict the task-tangent component of the demonstrated adjustment, then moves the selected joints by at most 0.025\,rad. Of four decreasing scales, each followed by two wrist corrections (0.035, 0.015), we keep the largest that leaves each wrist error within its tolerance or its initial value, whichever is larger.
\section{Kinematic Benchmarks}\label{sec:evaluation}
We evaluate nominal joint commands by forward kinematics. A command passes when both wrists are within 1\,mm and $0.2^\circ$ of their targets. Pass rates include all commands.

\subsection{Wrist tracking and arm posture on BONES-SEED}
From 62 held-out BONES-SEED motion groups, we replay 202 trajectories of up to 125 bilateral commands. Each solver starts at the demonstrated joints and advances from its own outputs. Table~\ref{tab:seed} compares five external method families. Both shoulder--elbow--wrist (SEW) variants share a learned prior. Only predictive QP sees future targets (100, 200 and 300\,ms).

\begin{table}[!t]
\centering\footnotesize
\caption{Tiangong, 23,218 bilateral commands on BONES-SEED. Pass requires both wrists within 1\,mm and $0.2^\circ$. TCP P95 pools the two arms. The last two columns measure agreement with the synchronized demonstration over all commands. Arrows indicate the preferred direction.}
\label{tab:seed}
\setlength{\tabcolsep}{3pt}
\begin{tabular}{@{}lrrrr@{}}\toprule
Method & \shortstack{Pass\\(\%) $\uparrow$} & \shortstack{TCP P95\\(mm) $\downarrow$} & \shortstack{Landmark\\(mm) $\downarrow$} & \shortstack{Segment\\($^\circ$) $\downarrow$} \\\midrule
Warm-start DLS~\cite{dampclassic} & 98.94 & 0.00069 & 4.81 & 2.81 \\
HL-IK (FiSTA + LM)~\cite{chen2025hlik} & 99.58 & 0.076 & 4.05 & 2.37 \\
SEW + diff. IK (1 step)~\cite{shi2026sew} & 97.73 & 0.263 & 4.56 & 2.42 \\
SEW + diff. IK (4 steps)~\cite{shi2026sew} & 97.62 & 0.00251 & 4.85 & 2.44 \\
Pose distance field + QP~\cite{gu2026pdf} & 98.73 & 0.00047 & 4.60 & 2.69 \\
Predictive QP~\cite{wolinski2025predictive} & 98.86 & 0.00072 & 4.81 & 2.81 \\
\midrule
HumarGen & 97.17 & 0.251 & 4.39 & 2.56 \\
\bottomrule
\end{tabular}
\end{table}

Landmark error averages distances at the shoulder, elbow, wrist and TCP. Segment error averages angular differences between successive landmarks. These short sequences start at demonstrated configurations, and every method stays within 5\,mm of the reference landmarks on average. HumarGen's mean landmark error falls between DLS and HL-IK, and the one-step SEW solver has larger landmark error but smaller segment error than HumarGen. On the commands tracked by DLS, HL-IK and HumarGen, HL-IK best matches the reference direction distributions (Table~\ref{tab:direction}). Figure~\ref{fig:angle} shows the most populated jointly tracked wrist neighborhood.

\subsection{Continuous wrist tracking on unseen LaFAN1 recordings}
All 77 held-out LaFAN1 recordings \cite{harvey2020lafan} are resampled from 30 to 50\,Hz, and each first frame is reserved for initialization. None of these recordings or their mirrors appears in the training manifests. All methods start at the demonstrated joints and track identical Tiangong FK targets from their own outputs. Warm-start DLS takes up to 16 iterations per command with rotation weight 0.25, damping $10^{-3}$, a 0.15\,rad iteration cap, joint limits and rated per-tick limits. HL-IK uses five past samples, the BONES-SEED FiSTA elbow predictor and eight Levenberg--Marquardt iterations, and this implementation reproduces its BONES-SEED pass decisions on all 23,218 commands.

\begin{figure}[!t]
\centering\includegraphics[width=\columnwidth]{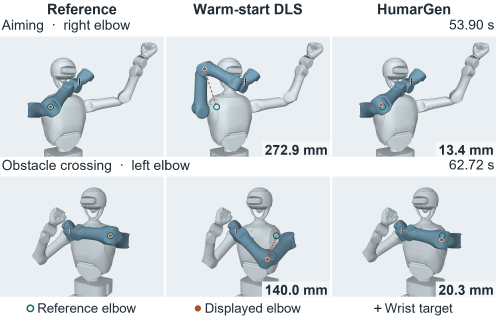}
\caption{Two LaFAN1 frames selected for late elbow differences in ideal position control. Both solvers track both wrists within 1\,mm and $0.2^\circ$. Labels give the 3D distance to the retargeted elbow. Each row uses one camera view.}
\label{fig:matchedpose}\end{figure}

We strengthen the numerical baselines in three ways (Table~\ref{tab:continuous}). Limit-aware DLS projects a joint-centering gradient into the null space (gain 0.03, offsets normalized by joint half-range). The centering and midpoint DLS pairs add a second candidate to warm-start DLS, solved either with this centering term or from the joint midpoints. Both candidates take up to 16 iterations, are rate-limited from the last accepted output, and are chosen per arm by HumarGen's selection rule (Sec.~\ref{sec:tracker}). The QP variants retain their BONES-SEED models and horizons.

\begin{table}[!t]\centering\footnotesize
\caption{Uninterrupted LaFAN1 replay (827,637 bilateral commands). Wrist P95 pools the arms. Pass rates (\%) require both wrists within the paired tolerances (mm/degrees). Elbow is the mean 3D distance to the synchronized reference over every command and arm.}\label{tab:continuous}
\setlength{\tabcolsep}{1.8pt}\begin{tabular*}{\columnwidth}{@{\extracolsep{\fill}}lrrrrrr@{}}\toprule
& \multicolumn{2}{c}{Wrist P95 $\downarrow$} & \multicolumn{3}{c}{Bilateral pass (\%) $\uparrow$} & Elbow $\downarrow$\\
Method & mm & deg & 0.5/0.1 & 1/0.2 & 2/0.4 & mm\\\midrule
DLS & 194.51 & 21.639 & 56.87 & 57.23 & 57.90 & 93.86\\
Limit-aware DLS & 171.88 & 19.383 & 71.28 & 71.47 & 71.84 & 70.56\\
Pose field + QP~\cite{gu2026pdf} & 146.60 & 18.716 & 54.59 & 55.50 & 56.84 & 107.60\\
Predictive QP~\cite{wolinski2025predictive} & 156.00 & 18.185 & 58.59 & 58.97 & 59.67 & 92.26\\
Centering DLS pair & 167.08 & 18.561 & 70.52 & 70.72 & 71.10 & 70.85\\
Midpoint DLS pair & 81.36 & 9.127 & 77.38 & 79.70 & 80.05 & 69.53\\
Four-start DLS & 110.16 & 11.760 & 70.73 & 72.61 & 73.12 & 76.54\\
Eight-start DLS & 90.67 & 11.212 & 74.72 & 76.59 & 77.03 & 74.64\\
HL-IK & 165.88 & 14.161 & 52.73 & 54.29 & 55.40 & 77.40\\
HumarGen & 0.666 & 0.051 & 89.93 & \textbf{93.14} & 94.15 & \textbf{33.13}\\\bottomrule
\end{tabular*}\end{table}

HumarGen tracks both wrists on 13.44 percentage points more commands than the midpoint DLS pair, the strongest numerical baseline (95\% interval $[8.61,19.22]$ from 10,000 paired resamples of whole recordings), and does better on 59 of the 77 recordings. Its mean elbow distance is less than half that of every baseline.

Additional starts do not close this gap. Four-start DLS perturbs the shoulder yaw of the previous output, and eight-start DLS also perturbs elbow yaw and pitch; both prefer the midpoint-pair candidates when several pass. Giving the perturbed starts priority instead lowers tracking to 65.56\% and 50.30\%, respectively. On one EPYC 9554 core, eight-start DLS takes 5.58\,ms per command at P95, versus 5.83\,ms for HumarGen, so at a similar computation budget it tracks 16.55 percentage points fewer commands.

\begin{figure}[!t]\centering\includegraphics[width=\columnwidth]{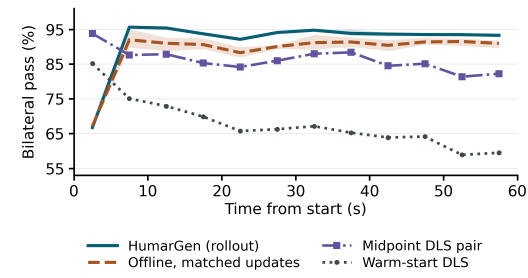}
\caption{Bilateral tracking on the first minute of each recording. Each point pools 250 commands per recording. Learned curves show means over three seeds with min--max shading. Both use the complete tracker. Each DLS curve is a deterministic replay.}\label{fig:time}\end{figure}

Figure~\ref{fig:time} shows where the difference arises. Warm-start DLS falls from 85.15\% in the first five seconds to 59.50\% at 55--60\,s, and the midpoint DLS pair falls from 93.80\% to 82.23\%. HumarGen starts lower, at 66.70\%, rises above 90\% in the next window and stays there for the rest of the minute (93.29\% at 55--60\,s, mean of three seeds). Filling the history with a 50-command DLS warm-up raises the first window to 83.46\% for the deployed model. The hardware trials use HumarGen from the first command.

\begin{figure*}[!t]
\centering\includegraphics[width=\textwidth]{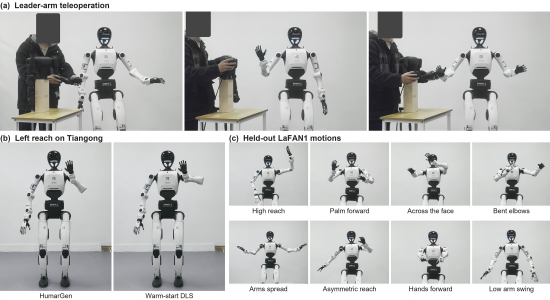}
\caption{Physical Tiangong experiments. (a) Bilateral leader-arm teleoperation. (b) The same left reach under HumarGen and warm-start DLS, about 16\,s into the first paired runs. With the same left-wrist target, the DLS elbow sits higher and farther out than the HumarGen elbow. (c) Eight held-out LaFAN1 motions executed by HumarGen.}
\label{fig:teleoperation}
\end{figure*}

Accurate wrist tracking does not by itself fix the elbow. Figure~\ref{fig:matchedpose} shows two deliberately selected frames in which both solvers track both wrists. Such differences are common. Among arm observations sampled at 5\,Hz on which both methods track both wrists, HumarGen is closer to the synchronized elbow by more than 100\,mm in 16.50\% and DLS in 0.29\%.

\paragraph{Posture agreement on independent recordings}
The synchronized elbow is only one acceptable posture, so we also score elbows against other people performing similar wrist motions. For each sample we collect elbows from \emph{other LaFAN1 recordings} whose wrists lie within 20\,mm and $8^\circ$ of the target, excluding the query recording and all training-bank examples. At least three other recordings supply such a reference for 27.47\% of the sampled arm observations. Among the 21,410 of these tracked by all three methods, the elbow lies more than 100\,mm from every reference on 2 observations for HumarGen, 1,098 for DLS and 389 for HL-IK. Halving the wrist neighborhood or enlarging it by half preserves this ranking.

\paragraph{Arm directions under one protocol}
On both corpora we partition each arm's target wrists into neighborhoods of 50\,mm and $15^\circ$, keep the commands tracked by all three methods, and require 24 arm samples from at least three motion groups (BONES-SEED) or recordings (LaFAN1). The features are the unit upper-arm direction and, for both links, the concatenated upper-arm and forearm directions divided by $\sqrt{2}$. We compute the sliced Wasserstein-1 distance to the synchronized demonstrations with 128 fixed projections and weight neighborhoods equally. This yields 116 BONES-SEED and 377 LaFAN1 neighborhoods, the latter from commands sampled at 5\,Hz. Both features give the same ranking within each corpus.

\begin{table}[!t]\centering\footnotesize
\caption{Posture distribution at matched bilateral wrist accuracy. Smaller sliced Wasserstein-1 distance ($\times10^{-3}$) indicates closer agreement with the retargeted demonstrations.}\label{tab:direction}
\begin{tabular}{@{}lrrrr@{}}\toprule
 & \multicolumn{2}{c}{BONES-SEED} & \multicolumn{2}{c}{LaFAN1}\\
Method & Upper $\downarrow$ & Both links $\downarrow$ & Upper $\downarrow$ & Both links $\downarrow$\\\midrule
DLS & 14.96 & 11.26 & 82.00 & 63.75\\
HL-IK & \textbf{9.38} & \textbf{6.89} & 54.29 & 42.48\\
HumarGen & 13.94 & 10.37 & \textbf{39.75} & \textbf{29.19}\\\bottomrule
\end{tabular}\end{table}

\subsection{What determines long-horizon tracking?}
\paragraph{Training on the tracker's own states}
To isolate rollout training, we keep the complete tracker fixed and train three posture predictors from each of three initializations. The first stops after the five supervised passes. The second continues on demonstrated histories for 1,053 further updates. The third spends the same updates, learning rate, batch sizes and number of examples on perturbed rollouts of the tracker, including stationary targets and wrist-compatible labels. Averaged over seeds, bilateral pass is 90.55\%, 90.02\% and 93.12\%, and mean distance to the synchronized elbow is 48.78, 50.23 and 33.08\,mm, respectively. Rollout training improves both measures for every seed, whereas the additional offline updates do not help on average.

Two further design choices help consistently but by smaller margins. For the deployed model, adding joint angles to the wrist history raises pass from 92.29\% to 93.07\% (95\% interval of the paired gain $[0.35,1.33]$ points) and lowers elbow distance from 37.75 to 33.06\,mm. Replacing wrist-compatible labels with the synchronized label lowers pass by 0.15--0.25 points at every seed.

The variational objective is not essential. A deterministic predictor with the same encoder and decoder averages 93.18\% bilateral pass and 32.95\,mm elbow distance over three seeds, against 93.12\% and 33.08\,mm for the deployed prior-mean CVAE. On wrist neighborhoods tracked by both predictors, DLS and HL-IK, their mean direction distances differ by at most $0.14\times10^{-3}$, and the deterministic predictor is closer at two of three seeds.

\paragraph{Contributions of the two candidates}
Table~\ref{tab:components} removes or replaces parts of the deployed tracker. Without Cartesian correction, the rate-bounded proposal almost never meets the tolerance. Each candidate alone tracks about 90\% of commands. Selecting between them raises tracking to 93.14\%, while the elbow distance stays close to that of the history candidate and well below that of the previous-command candidate.

\begin{table}[!t]\centering\footnotesize
\caption{LaFAN1 component and null-space controls. Pass counts all bilateral commands. Elbow is the mean 3D distance to the synchronized demonstration over all arm observations.}\label{tab:components}
\setlength{\tabcolsep}{3pt}\begin{tabular}{@{}lrr@{}}\toprule
Configuration & Pass (\%) $\uparrow$ & Elbow (mm) $\downarrow$\\\midrule
Rate-bounded proposal, no correction & 0.00 & 52.76\\
Previous-command candidate alone & 89.54 & 50.77\\
History candidate + posture adjustment & 89.75 & 32.80\\
Previous-command cand.\ + adjustment$^{a}$ & 91.31 & 41.10\\
Both candidates, learned gain (deployed) & 93.14 & 33.13\\
Both candidates, analytical gain$^{b}$ & 93.93 & 35.75\\\midrule
DLS reimplementation, task only$^{c}$ & 57.89 & 93.59\\
DLS with proposal, $\alpha=0.01$ & 65.25 & 69.14\\
DLS with proposal, $\alpha=0.03$ & 64.16 & 67.69\\
DLS with proposal, $\alpha=0.10$ & 53.89 & 70.34\\\bottomrule
\end{tabular}\\[-1pt]
\parbox{.96\columnwidth}{\scriptsize $^{a}$The posture adjustment still receives the refined history proposal. $^{b}$Only the history-branch gain is replaced. $^{c}$Batched implementation shared by the null-space rows. The DLS of Table~\ref{tab:continuous} reaches 57.23\%.}
\end{table}

Replacing the learned gain of the history branch with its analytical teacher lowers wrist position P95 from 0.666 to 0.082\,mm and raises tracking by 0.79 percentage points, at the cost of 2.62\,mm in mean elbow distance. The posture proposal can also guide DLS directly through a null-space term $\alpha(I-J^\#J)(q_{\mathrm{prior}}-q)$ added at each iteration. All three gains bring the elbow closer to the demonstration, but tracking stays below 66\%. The proposal is therefore most useful as the starting point for wrist correction, not as a secondary objective.
\section{Hardware Validation}\label{sec:hardware}
\subsection{Paired wrist-command replay on Tiangong}
We replayed two LaFAN1 motions on Tiangong at 50\,Hz with the waist and legs fixed. Within each task, HumarGen and warm-start DLS started from the same planned posture and received the same wrist targets under joint-position control. Each setpoint carried a 0.5\,rad/s speed parameter for the drive and was limited to 0.008\,rad per tick. We report wrist poses and elbow positions by forward kinematics of the joint encoders.

The first task is a walking arm swing of 3,517 commands with three forward-and-return cycles, run once per solver. The second task tests the posture difference directly. We selected frames 6040--6100 of LaFAN1 \texttt{walk3\_subject5} because the two solvers' elbows separated there in simulation, as they do on 16.50\% of jointly tracked offline observations (Sec.~\ref{sec:evaluation}). After a 13.34\,s smooth lead-in, the left wrist follows the slowed segment and moves up to 18.1\,cm, while the right wrist holds its target. We ran three pairs of 1,312 commands and alternated which solver went first.

\begin{table}[!t]\centering\footnotesize
\caption{Encoder-FK measurements on Tiangong. Wrist P95 pools both arms. Pass requires both wrists within 1\,mm and $0.2^\circ$. Matched elbow distance uses the commands passed by both solvers within each pair.}\label{tab:physical}
\setlength{\tabcolsep}{2.3pt}
\begin{tabular*}{\columnwidth}{@{\extracolsep{\fill}}lrrrr@{}}\toprule
& \multicolumn{2}{c}{Arm swing (1 pair)} & \multicolumn{2}{c}{Left reach (3 pairs)}\\
Measurement & HumarGen & DLS & HumarGen & DLS\\\midrule
Wrist pos. P95 (mm) $\downarrow$ & 0.411 & 0.390 & 1.017 & 1.010\\
Wrist rot. P95 ($^\circ$) $\downarrow$ & 0.134 & 0.143 & 0.237 & 0.222\\
Bilateral pass (\%) $\uparrow$ & 97.24 & 95.54 & 80.69 & 83.38\\
Mean elbow (mm) $\downarrow$ & 11.43 & 13.10 & 28.58 & 64.30\\
Matched elbow (mm) $\downarrow$ & 11.40 & 13.14 & 28.40 & 67.21\\\bottomrule
\end{tabular*}\end{table}

On the left reach, HumarGen kept the elbows much closer to the demonstration. On the commands that both solvers tracked, the mean distance from the encoder-derived elbows to the synchronized reference was 28.40\,mm for HumarGen and 67.21\,mm for DLS, and the ordering held in each of the three pairs. In the 13.34--18.34\,s window fixed before testing, the left elbow lay 79.30\,mm from the reference under HumarGen and 186.67\,mm under DLS, and the DLS left elbow was visibly lifted outward (Fig.~\ref{fig:teleoperation}(b)). The physical elbows followed the commanded ones closely, with mean deviations of 0.10 and 0.12\,mm.

Wrist tracking on the left reach was limited by the servos rather than the solvers. FK of the nominal outputs and of the transmitted setpoints met both tolerances on every command for both methods, and no setpoint step reached the per-tick limit. With encoder feedback, both reached a wrist position P95 of about 1.0\,mm, at the tolerance boundary. Position errors exceeded 1\,mm on similar numbers of commands (418 and 420), and orientation errors exceeded $0.2^\circ$ on 631 and 518.

On the arm swing, both solvers kept wrist position error below 1\,mm throughout. Every solver call finished within the 20\,ms period on the onboard computer, with maximum computation times of 18.03\,ms for HumarGen and 0.85\,ms for DLS, excluding communication and drive latency.

\subsection{Live bilateral teleoperation}
The operator guided two leader arms with the robot's arm kinematics. Their FK supplied the wrist targets, from which HumarGen generated the robot's joint commands (Fig.~\ref{fig:teleoperation}(a)). Figure~\ref{fig:teleoperation}(c) shows overhead, lateral and cross-body reaches from held-out LaFAN1 motions.
\section{Discussion and Conclusion}
Over a continuous stream of wrist commands, the posture chosen at one step constrains the next. Warm-start DLS drifts toward joint limits, and additional numerical starts slow this drift without restoring posture agreement: the midpoint DLS pair stays 69.53\,mm from the synchronized elbow on average, against 33.13\,mm for HumarGen. Rollout training reduces this distance by about a third at matched update budgets, whereas the variational objective matters little. Posture agreement also depends on the setting. HL-IK is closest on short BONES-SEED sequences that start at demonstrated configurations, and HumarGen is closest on uninterrupted LaFAN1 recordings. Because the two protocols also differ in motion source, this contrast does not isolate horizon length.

\paragraph{Limitations and conclusion}
The hardware trials reproduced the elbow difference in three paired reaches, but the link between missed targets and joint limits comes from kinematic replay. Absolute TCP accuracy beyond encoder FK, arm--torso clearance and other robots remain untested. Training a sequential posture predictor on the states its own tracker reaches keeps arm postures accurate and close to human demonstrations over minute-long command streams.

\bibliographystyle{IEEEtran}
\bibliography{references}

@misc{chen2025hlik,
  author={Chen, Bingjie and Wang, Zihan and Han, Zhe and Pan, Guoping and Cheng, Yi and Han, Chenxi and Liu, Houde},
  title={{HL-IK}: A Lightweight Implementation of Human-Like Inverse Kinematics in Humanoid Arms},
  year={2025}, howpublished={arXiv:2509.20263v3}
}

@misc{gu2026pdf,
  author={Gu, Yi and Gao, Yukang and Zhou, Yangchen and Chen, Xingyu and Feng, Yixiao and Zhao, Mingle and Mo, Yunyang and Wang, Zhaorui and Xu, Lixin and Xu, Renjing},
  title={Pose Distance Fields for Humanoid Robots},
  year={2026}, howpublished={arXiv:2602.04851v2}
}

@article{ames2022ikflow,
  author={Ames, Barrett and Morgan, Jeremy and Konidaris, George},
  title={{IKFlow}: Generating Diverse Inverse Kinematics Solutions},
  journal={IEEE Robotics and Automation Letters},
  year={2022}, volume={7}, number={3}, pages={7177--7184}, doi={10.1109/LRA.2022.3181374}
}

@misc{yang2026mimicik,
  author={Yang, Jiahao and Yan, Shenhao and Feng, Fan and Yao, Chengsi and Wang, Ge and Mai, Zhixin and Zhao, Yiming and Han, Yatong},
  title={{MimicIK}: Real-Time Generative Inverse Kinematics from Teleoperation with {FK} Consistency},
  year={2026}, howpublished={arXiv:2606.15148v2}
}

@article{elias2024,
  author={Elias, Alexander J. and Wen, John T.},
  title={Redundancy Parameterization and Inverse Kinematics of {7-DOF} Revolute Manipulators},
  year={2024}, journal={Mechanism and Machine Theory}, volume={204}, pages={105824}, doi={10.1016/j.mechmachtheory.2024.105824}
}

@article{chiaverini1997,
  author={Chiaverini, S.},
  title={{Singularity-robust task-priority redundancy resolution for real-time kinematic control of robot manipulators}},
  year={1997},
  journal={IEEE Transactions on Robotics and Automation},
  volume={13},
  number={3},
  pages={398-410},
  doi={10.1109/70.585902}
}

@article{ikgeo2025,
  author={Elias, Alexander J. and Wen, John T.},
  title={{IK-Geo: Unified robot inverse kinematics using subproblem decomposition}},
  year={2025},
  journal={Mechanism and Machine Theory},
  volume={209},
  pages={105971},
  doi={10.1016/j.mechmachtheory.2025.105971}
}

@article{ggik2025,
  author={Limoyo, Oliver and Maric, Filip and Giamou, Matthew and Alexson, Petra and Petrovic, Ivan and Kelly, Jonathan},
  title={{Generative Graphical Inverse Kinematics}},
  year={2025},
  journal={IEEE Transactions on Robotics},
  volume={41},
  pages={1002-1018},
  doi={10.1109/tro.2024.3521862}
}

@article{asmanipulate,
  author={Ma, Ziqi and Tian, Changda and Gao, Yue},
  title={{Manipulate as human: learning task-oriented manipulation skills by adversarial motion priors}},
  year={2025},
  journal={Robotica},
  volume={43},
  number={6},
  pages={2320-2332},
  doi={10.1017/s0263574725001444}
}

@inproceedings{cppflow2024,
  author={Jeremy Morgan and David Millard and Gaurav S. Sukhatme},
  title={{CppFlow: Generative Inverse Kinematics for Efficient and Robust Cartesian Path Planning}},
  year={2024},
  booktitle={IEEE International Conference on Robotics and Automation (ICRA)},
  doi={10.1109/icra57147.2024.10611724}
}

@inproceedings{cycleik2023,
  author={Jan-Gerrit Habekost and Erik Strahl and Philipp Allgeuer and Matthias Kerzel and Stefan Wermter},
  title={{CycleIK: Neuro-inspired Inverse Kinematics}},
  year={2023},
  booktitle={International Conference on Artificial Neural Networks (ICANN)},
  doi={10.1007/978-3-031-44207-0_38}
}

@article{graphik2022,
  author={Matthew Giamou and Filip Maric and David M. Rosen and Valentin Peretroukhin and Nicholas Roy and Ivan K. Petrovic and Jonathan W. Kelly},
  title={{Convex Iteration for Distance-Geometric Inverse Kinematics}},
  year={2022},
  journal={IEEE Robotics and Automation Letters},
  doi={10.1109/lra.2022.3141763}
}

@article{dampclassic,
  author={Yoshihiko Nakamura and Hideo Hanafusa},
  title={{Inverse Kinematic Solutions With Singularity Robustness for Robot Manipulator Control}},
  year={1986},
  journal={Journal of Dynamic Systems, Measurement, and Control},
  doi={10.1115/1.3143764}
}

@article{harvey2020lafan,
  author={Harvey, F{\'e}lix G. and Yurick, Mike and Nowrouzezahrai, Derek and Pal, Christopher},
  title={Robust Motion In-betweening},
  journal={ACM Transactions on Graphics},
  volume={39},
  number={4},
  pages={60:1--60:12},
  year={2020},
  doi={10.1145/3386569.3392480}
}

@misc{bonesseed2026,
  author={{Bones Studio}},
  title={{BONES-SEED}: Skeletal Everyday Embodiment Dataset},
  year={2026},
  url={https://bones.studio/datasets/seed}
}

@misc{somaretgt,
  author={{NVIDIA}},
  title={{SOMA Retargeter}},
  url={https://github.com/NVIDIA/soma-retargeter}
}

@article{shi2026sew,
  author={Shi, Yapeng and Chen, Zhen and Mokiets, Ivan and Piao, Songhao and Zhang, Teng and Zhang, Lianzhao},
  title={A Hybrid Inverse Kinematics Framework for Biomimetic Redundancy Resolution in {7-DoF} Humanoid Arms},
  journal={Biomimetics},
  year={2026}, volume={11}, number={6}, pages={408},
  doi={10.3390/biomimetics11060408}
}

@article{wolinski2025predictive,
  author={Woli{\'n}ski, {\L}ukasz and Wojtyra, Marek},
  title={Predictive Inverse Kinematics with Trajectory Scaling for Redundant Manipulators Based on Quadratic Optimization},
  journal={Mechanism and Machine Theory},
  year={2025}, volume={209}, pages={105988},
  doi={10.1016/j.mechmachtheory.2025.105988}
}

@inproceedings{phc2023,
  author={Zhengyi Luo and Jinkun Cao and Alexander Winkler and Kris Kitani and Weipeng Xu},
  title={{Perpetual Humanoid Control for Real-time Simulated Avatars}},
  year={2023},
  booktitle={IEEE/CVF International Conference on Computer Vision (ICCV)},
  doi={10.1109/iccv51070.2023.01000}
}

@misc{curobo2023,
  author={Sundaralingam, Balakumar and Hari, Siva Kumar Sastry and Fishman, Adam and Garrett, Caelan and Van Wyk, Karl and Blukis, Valts and Millane, Alexander and Oleynikova, Helen and Handa, Ankur and Ramos, Fabio and Ratliff, Nathan and Fox, Dieter},
  title={{cuRobo: Parallelized Collision-Free Minimum-Jerk Robot Motion Generation}},
  year={2023},
  howpublished={arXiv:2310.17274v2}
}

@inproceedings{anyteleop2023,
  author={Qin, Yuzhe and Yang, Wei and Huang, Binghao and Van Wyk, Karl and Su, Hao and Wang, Xiaolong and Chao, Yu-Wei and Fox, Dieter},
  title={{AnyTeleop: A General Vision-Based Dexterous Robot Arm-Hand Teleoperation System}},
  year={2023},
  booktitle={Robotics: Science and Systems (RSS)}, doi={10.15607/RSS.2023.XIX.015}
}

@inproceedings{h2o2024,
  author={He, Tairan and Luo, Zhengyi and Xiao, Wenli and Zhang, Chong and Kitani, Kris and Liu, Changliu and Shi, Guanya},
  title={{Learning Human-to-Humanoid Real-Time Whole-Body Teleoperation}},
  year={2024},
  booktitle={IEEE/RSJ International Conference on Intelligent Robots and Systems (IROS)},
  doi={10.1109/IROS58592.2024.10801984}
}

@misc{omni2024,
  author={He, Tairan and Luo, Zhengyi and He, Xialin and Xiao, Wenli and Zhang, Chong and Zhang, Weinan and Kitani, Kris and Liu, Changliu and Shi, Guanya},
  title={{OmniH2O: Universal and Dexterous Human-to-Humanoid Whole-Body Teleoperation and Learning}},
  year={2024},
  howpublished={arXiv:2406.08858v1}
}

@misc{openvision2024,
  author={Cheng, Xuxin and Li, Jialong and Yang, Shiqi and Yang, Ge and Wang, Xiaolong},
  title={{Open-TeleVision: Teleoperation with Immersive Active Visual Feedback}},
  year={2024},
  howpublished={arXiv:2407.01512v2}
}

@inproceedings{exbody2024,
  author={Cheng, Xuxin and Ji, Yandong and Chen, Junming and Yang, Ruihan and Yang, Ge and Wang, Xiaolong},
  title={{Expressive Whole-Body Control for Humanoid Robots}},
  year={2024},
  booktitle={Robotics: Science and Systems (RSS)},
  doi={10.15607/RSS.2024.XX.107}
}

@inproceedings{exbody22026,
  author={Ji, Mazeyu and Peng, Xuanbin and Liu, Fangchen and Li, Jialong and Yang, Ge and Cheng, Xuxin and Wang, Xiaolong},
  title={{ExBody2: Advanced Expressive Humanoid Whole-Body Control}},
  year={2026},
  booktitle={IEEE International Conference on Robotics and Automation (ICRA)}, pages={613--620}, doi={10.1109/ICRA57385.2026.11696204}
}

@misc{humanplus2024,
  author={Fu, Zipeng and Zhao, Qingqing and Wu, Qi and Wetzstein, Gordon and Finn, Chelsea},
  title={{HumanPlus: Humanoid Shadowing and Imitation from Humans}},
  year={2024},
  howpublished={arXiv:2406.10454v1}
}

@misc{beyond2025,
  author={Liao, Qiayuan and Truong, Takara E. and Huang, Xiaoyu and Gao, Yuman and Tevet, Guy and Sreenath, Koushil and Liu, C. Karen},
  title={{BeyondMimic: From Motion Tracking to Versatile Humanoid Control via Guided Diffusion}},
  year={2025},
  howpublished={arXiv:2508.08241v4}
}

@article{amp2021,
  author={Peng, Xue Bin and Ma, Ze and Abbeel, Pieter and Levine, Sergey and Kanazawa, Angjoo},
  title={{AMP: Adversarial Motion Priors for Stylized Physics-Based Character Control}},
  year={2021},
  journal={ACM Transactions on Graphics},
  doi={10.1145/3450626.3459670}
}

@article{ase2022,
  author={Peng, Xue Bin and Guo, Yunrong and Halper, Lina and Levine, Sergey and Fidler, Sanja},
  title={{ASE: Large-Scale Reusable Adversarial Skill Embeddings for Physically Simulated Characters}},
  year={2022},
  journal={ACM Transactions on Graphics},
  doi={10.1145/3528223.3530110}
}

@inproceedings{rotation2019,
  author={Zhou, Yi and Barnes, Connelly and Lu, Jingwan and Yang, Jimei and Li, Hao},
  title={{On the Continuity of Rotation Representations in Neural Networks}},
  year={2019},
  booktitle={IEEE/CVF Conference on Computer Vision and Pattern Recognition (CVPR)}, doi={10.1109/CVPR.2019.00589}
}

@misc{ikspark2024,
  author={Wu, Liangting and Tron, Roberto},
  title={{IKSPARK: Obstacle-Aware Inverse Kinematics via Convex Optimization}},
  year={2024},
  howpublished={arXiv:2403.12235v2}
}

@misc{ikdiffuser2025,
  author={Zhang, Zeyu and Jiao, Ziyuan},
  title={{IKDiffuser: a Diffusion-based Generative Inverse Kinematics Solver for Kinematic Trees}},
  year={2025},
  howpublished={arXiv:2506.13087v4}
}

@misc{conditional2026,
  author={Zhang, Kaitlyn and Lozano-Perez, Tomas and Kaelbling, Leslie Pack},
  title={{Generalized Inverse Kinematics via Conditional Flow}},
  year={2026},
  howpublished={arXiv:2611.15565v1}
}

@misc{morphik2026,
  author={Clasmeier, Lennart and Habekost, Jan Gerrit and Weber, Cornelius and Wermter, Stefan},
  title={{MorphIK: Morphology-Conditioned Neural Inverse Kinematics for Unknown Robots}},
  year={2026},
  howpublished={arXiv:2609.29908v1}
}

@inproceedings{gmr2026,
  author={Araujo, Joao Pedro and Ze, Yanjie and Xu, Pei and Wu, Jiajun and Liu, C. Karen},
  title={{Retargeting Matters: General Motion Retargeting for Humanoid Motion Tracking}},
  year={2026},
  booktitle={IEEE International Conference on Robotics and Automation (ICRA)},
  doi={10.1109/ICRA57385.2026.11697263}
}

@inproceedings{sohn2015cvae,
  author={Sohn, Kihyuk and Lee, Honglak and Yan, Xinchen},
  title={Learning Structured Output Representation using Deep Conditional Generative Models},
  booktitle={Advances in Neural Information Processing Systems}, year={2015}, volume={28}
}

@inproceedings{ross2011dagger,
 author={Ross, St\'ephane and Gordon, Geoffrey J. and Bagnell, J. Andrew},
 title={A reduction of imitation learning and structured prediction to no-regret online learning},
 booktitle={Proc. AISTATS}, year={2011}, pages={627--635}}

@inproceedings{bengio2015scheduled,
 author={Bengio, Samy and Vinyals, Oriol and Jaitly, Navdeep and Shazeer, Noam},
 title={Scheduled sampling for sequence prediction with recurrent neural networks},
 booktitle={Advances in Neural Information Processing Systems}, volume={28}, year={2015}}

@inproceedings{lee2016mcl,
 author={Lee, Stefan and Purushwalkam Shiva Prakash, Senthil and Cogswell, Michael and Ranjan, Viresh and Crandall, David and Batra, Dhruv},
 title={Stochastic multiple choice learning for training diverse deep ensembles},
 booktitle={Advances in Neural Information Processing Systems}, volume={29}, year={2016}}

@article{luo1992drift,
 author={Luo, Shengwu and Ahmad, Shaheen}, title={Predicting the drift motion for kinematically redundant robots},
 journal={IEEE Trans. Syst., Man, Cybern.}, year={1992}, volume={22}, number={4}, pages={717--728}, doi={10.1109/21.156584}}
\end{document}